\documentclass[conference]{IEEEtran}
\IEEEoverridecommandlockouts 
\usepackage{times}

\usepackage[numbers]{natbib}
\usepackage{multicol}
\usepackage[bookmarks=true]{hyperref}
\usepackage{graphicx}
\usepackage{amsmath,amssymb}
\usepackage{booktabs}
\usepackage{multirow}
\usepackage{stfloats}
\usepackage{xcolor}
\usepackage{colortbl}
\definecolor{wmc}{RGB}{31,119,180}  
\definecolor{simc}{RGB}{214,39,40}  
\DeclareRobustCommand{\wmkey}{\textcolor{wmc!55}{\rule{0.7em}{0.7em}}~\textcolor{wmc}{world model}}
\DeclareRobustCommand{\simkey}{\textcolor{simc!55}{\rule{0.7em}{0.7em}}~\textcolor{simc}{simulator}}
\usepackage{xspace}

\graphicspath{{figure/}}
\newcommand{\robot}{MK1\xspace}
\newcommand{\zh}{\hat\zeta}

\begin{document}

\title{World-Model-Based System Identification and Adaptive Humanoid Control}

\author{\IEEEauthorblockN{Wenxi Chen,
Vittorio Pastore,
Alessandro Roncone,
Mac Schwager}
\IEEEauthorblockA{Foundation Future Industries, Inc.}
\thanks{This work was conducted during Wenxi Chen's internship at Foundation Robotics. Wenxi Chen is a Ph.D. candidate at Purdue University. Alessandro Roncone is an associate professor at the University of Colorado Boulder, and Mac Schwager is an associate professor at Stanford University. The authors thank the entire Foundation Robotics team for their support throughout this project.}
}


\makeatletter
\let\stageone@maketitle\@maketitle
\newlength{\teaserabove}\setlength{\teaserabove}{5pt}  
\newlength{\teasercap}\setlength{\teasercap}{0pt}       
\newlength{\teaserbelow}\setlength{\teaserbelow}{5pt}  
\renewcommand{\@maketitle}{\stageone@maketitle
  \par\vspace{\teaserabove}\noindent\begin{minipage}{\textwidth}\def\@captype{figure}\setcounter{figure}{0}\centering
  \setlength{\abovecaptionskip}{\teasercap}\setlength{\belowcaptionskip}{0pt}
  \includegraphics[width=0.98\textwidth]{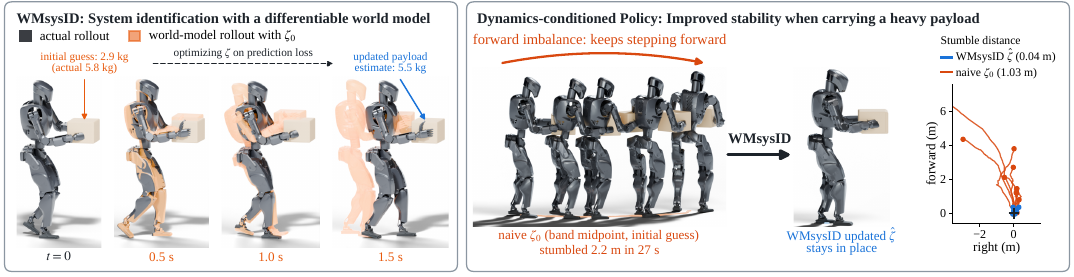}
\caption{Adaptive humanoid control with \textbf{W}orld-\textbf{M}odel-based \textbf{sys}tem \textbf{ID}entification (WMsysID).
Left: WMsysID identifies dynamics parameters, such as hand payload mass, by minimizing multi-step world-model prediction errors.
Right: Providing identified dynamics parameters to a dynamics-conditioned policy improves standing stability when carrying heavy payloads. Hardware results are shown in Fig.~\ref{fig:hw-overlay}.}
  \label{fig:teaser}
  \end{minipage}\par\vspace{\teaserbelow}}

\makeatother

\maketitle

\begin{figure*}[t]
\centering
\includegraphics[width=0.98\textwidth]{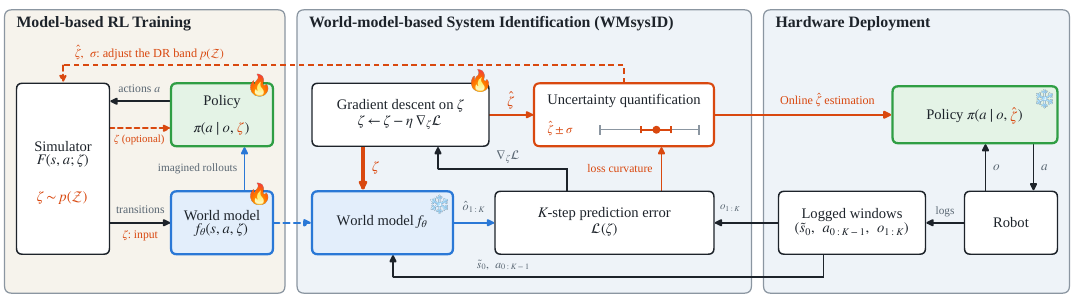}
\vspace{-4pt}
\caption{Overview of \textbf{WMsysID} and its applications.
WMsysID uses a differentiable world model trained in simulation for system identification, optimizing dynamics parameters $\zeta$ through gradient descent to minimize multi-step prediction errors on hardware rollouts.
Its scalability enables simultaneous identification of many dynamics parameters for \textbf{real-to-sim DR refinement}, while its computational efficiency enables \textbf{online adaptive control} by providing continuously updated parameter estimates as privileged observations to a dynamics-conditioned policy.
We further quantify identification uncertainty from loss curvature to mitigate the influence of unreliable parameter estimates on DR refinement and policy adaptation.}
\label{fig:system}
\vspace{-4pt}
\end{figure*}

\begin{abstract}
Efficient and reliable system identification is essential for bridging the sim-to-real gap and adapting robot policies to changing physical conditions. We present WMsysID, which leverages differentiable world models for system identification in both model-based and model-free reinforcement learning. By optimizing dynamics parameter inputs to minimize multi-step prediction errors on hardware rollouts, WMsysID enables gradient-based identification without requiring simulator evaluations. WMsysID generalizes across diverse robot morphologies, including humanoids, quadrupeds, and robotic manipulators, achieving accurate identification within seconds in simulation. WMsysID scales from 5 to 94 domain randomization (DR) parameters with only a modest increase in computation time, achieving a normalized identification error of 0.073 when jointly estimating 65 humanoid dynamics parameters. Through an extensive identifiability analysis, we demonstrate that calibrated loss curvature provides a meaningful measure of identification uncertainty and enables the detection of unreliable parameter estimates. On humanoid hardware, uncertainty-aware DR refinement facilitates real-to-sim iteration, reducing unwanted stepping from 24.9\% to 5.9\%. The computational efficiency of WMsysID further enables online payload identification and provides updated dynamics parameter estimates as privileged observations to a dynamics-conditioned policy, reducing post-stop stepping from 32.2\% to 19.0\% when carrying a payload.
Project page: \url{https://wenxichen2746.github.io/WMsysID/}
\end{abstract}

\IEEEpeerreviewmaketitle

\section{Introduction}
Domain randomization (DR) is widely used to train robot policies that are robust to discrepancies between simulation and hardware~\cite{tobin2017domain,peng2018sim}. However, choosing DR ranges involves a trade-off: broad ranges can compromise policy performance~\cite{xie2021dynamics}, while ranges that exclude the real robot's dynamics can lead to poor deployment performance. Estimating the physical parameters of the robot from hardware data can inform the choice of DR ranges and provide information for policy adaptation during deployment.

System identification for legged robots commonly relies on black-box optimization with a simulator in the loop~\cite{bjelonic2025towards,sobanbabu2025sampling}. Candidate parameters are evaluated by replaying recorded actions in simulation, often using evolution strategies such as CMA-ES~\cite{hansen2001completely}. Repeated simulation can be computationally expensive, particularly as the number of parameters increases. Differentiable simulators offer an alternative~\cite{kovalev2025achieving,wang2026halo}, but gradients through contact dynamics can be unreliable~\cite{suh2022differentiable}.

Recent model-based reinforcement learning (MBRL) methods use differentiable world models to accelerate policy training for legged robots, including humanoids~\cite{li2025robotic,liao2026supermimic}. These world models take DR parameters $\zeta$ as inputs to predict robot dynamics under varying physical conditions. We propose \textbf{W}orld-\textbf{M}odel-based \textbf{sys}tem \textbf{ID}entification (\textbf{WMsysID}), which repurposes such a DR-conditioned world model for gradient-based system identification at test time. Instead of updating the model weights, we optimize $\zeta$ to minimize multi-step prediction errors on hardware rollouts (Fig.~\ref{fig:system}). The world model can be reused from MBRL training or trained separately in simulation for a model-free policy.

Our contributions are summarized as follows:
\begin{enumerate}
\item \textbf{Efficient and scalable system identification.}
We demonstrate that differentiable world models enable fast system identification in high-dimensional DR spaces and provide a detailed identifiability analysis of various dynamics parameters used in humanoid robot training.

\item \textbf{Uncertainty quantification for system identification.}
We develop a loss-curvature-based method to quantify identification uncertainty and demonstrate its effectiveness in assessing the reliability of individual parameter estimates.

\item \textbf{Downstream applications in humanoid control.}
We validate two applications of WMsysID on humanoid hardware: uncertainty-aware real-to-sim refinement of DR ranges and online adaptive control through online system identification. We demonstrate that both applications improve policy performance on hardware.
\end{enumerate}


\section{Related Work}

\textbf{System identification and DR refinement.}
Simulator-based methods estimate dynamics parameters through black-box optimization~\cite{bjelonic2025towards,sobanbabu2025sampling} or refine DR distributions using hardware data~\cite{chebotar2019closing}. DROPO~\cite{tiboni2023dropo} explicitly accounts for parameter uncertainty, while COMPASS~\cite{huang2023went} addresses scalability through differentiable causal discovery. Differentiable physics and learned dynamics models also enable gradient-based identification~\cite{kovalev2025achieving,wang2026halo,li2019learning}. We investigate the efficiency and scalability of reusing DR-conditioned world models for system identification and uncertainty-aware DR refinement.

\textbf{Online adaptation.}
Learning-based methods infer explicit dynamics parameters~\cite{yu2017preparing,li2026rapid} or latent representations~\cite{lee2020learning,kumar2021rma} from interaction histories. Model-based controllers estimate inertial parameters for payload adaptation~\cite{foster2024physically}, while EXI-Net~\cite{murooka2020exinet} uses learned dynamics for online identification and action optimization. 
Building on these studies, WMsysID extends the use of world models in MBRL to high-dimensional system identification for humanoid control. We investigate its computational scalability and demonstrate the importance of identification uncertainty for DR refinement and online policy adaptation.

\textbf{World models for legged control.}
Learned dynamics models have long been used for policy optimization~\cite{sutton1991dyna,janner2019trust,hafner2025mastering}. For legged robots, \citet{li2025robotic} optimize locomotion policies through a neural simulator, SuperMimic~\cite{liao2026supermimic} scales this approach to humanoid whole-body tracking with a DR-conditioned world model, and Contact-UAN~\cite{fey2026contactuan} learns a residual actuator model. These models take the DR parameters as inputs, which WMsysID optimizes for identification.

\textbf{Classical identification.}
Rigid-body dynamics are linear in the inertial parameters, which enables least-squares estimation~\cite{atkeson1986estimation,gautier1990direct}, optimal excitation~\cite{swevers1997optimal}, and physically consistent fitting~\cite{wensing2018linear}. These methods typically require torque sensing and dedicated excitation trajectories, and do not cover contact or actuation delays. WMsysID instead uses rollouts of the deployed policy with onboard proprioception.

\begin{figure*}[t]
\centering
\includegraphics[width=0.97\textwidth]{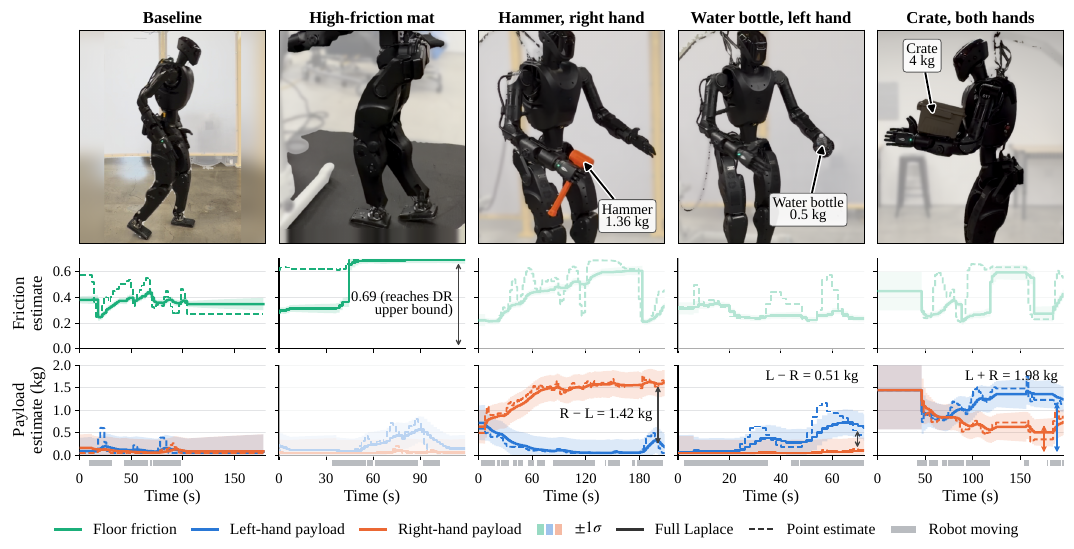}
\vspace{-4pt}
\caption{Online identification of floor friction and hand payloads. Point estimates (dashed) are obtained online, while full Laplace estimates (solid, $\pm1\sigma$ shading) use replayed trajectories. Gray bars indicate robot motion; without motion, estimates remain nearly unchanged with high uncertainty. Single-hand payload differences are identified within 0.1\,kg of the measured masses. Elbow support and uneven weight distribution of the crate result in lower and asymmetric wrist payload estimates.}
\label{fig:hw-sessions}
\vspace{-4pt}
\end{figure*}

\section{Method}\label{sec:method}
We introduce the formulation of WMsysID, which uses a differentiable world model for system identification, and present its two applications in robot control: real-to-sim refinement and online estimation of privileged dynamics parameters for policy adaptation.

\subsection{DR-conditioned world model}
Let $s_t$ denote the robot state and $a_t$ the action. The simulator dynamics are $s_{t+1}=F(s_t,a_t;\zeta)$, where $\zeta\in\mathcal{Z}=\prod_{i=1}^{d}[\underline\zeta_i,\overline\zeta_i]$ denotes the dynamics parameters randomized during training. During deployment, the corresponding physical parameters $\zeta^\star$ are unknown and may lie outside the training ranges.

We use a differentiable world model $f_\theta(s_t,a_t,\zeta)\mapsto\hat s_{t+1}$ trained to predict simulator dynamics across the DR ranges. In MBRL, this model can be reused from policy training~\cite{liao2026supermimic}; for model-free RL, an auxiliary world model can be trained on simulated policy rollouts. WMsysID uses either model with its weights frozen during identification.

\subsection{Gradient-based system identification}
On hardware, only a subset of the robot state is observable. We denote the observation mapping by $o_t=h(s_t)$, where $o_t$ includes joint positions, joint velocities, base angular velocity, and projected gravity.
We divide a recorded rollout into $N$ windows of $K$ control steps, $\mathcal{D}=\{(\tilde s^n_0,a^n_{0:K-1},o^n_{1:K})\}_{n=1}^N$, where $\tilde s^n_0$ is the initial state with unmeasured components supplied by a state estimator.
Given a candidate $\zeta$, we roll out the world model using the recorded actions:
\begin{equation}
\hat s^n_0=\tilde s^n_0,\qquad
\hat s^n_{k+1}=f_\theta(\hat s^n_k,a^n_k,\zeta).
\end{equation}
We compute the multi-step prediction loss in the observation space:
\begin{equation}
\mathcal{L}(\zeta)=\frac{1}{NK}
\sum_{n=1}^{N}\sum_{k=1}^{K}
\rho_c\left(
\left\|W\left(h(\hat s^n_k(\zeta))-o^n_k\right)\right\|_2^2
\right),
\label{eq:loss}
\end{equation}
where $W$ normalizes each observation channel by the standard deviation of its one-step change in nominal simulation, and $\rho_c(x)=c\log(1+x/c)$ with $c>0$ reduces the influence of large prediction errors.

We estimate the unknown dynamics parameters by solving
\begin{equation}
\zh=\arg\min_{\zeta\in\mathcal{Z}}\mathcal{L}(\zeta)
\end{equation}
using a gradient-based optimizer such as Adam~\cite{kingma2015adam}. To enforce the DR bounds, we normalize $\zeta$ to $z\in[0,1]^d$ and optimize through a sigmoid parameterization initialized at the DR midpoint.
Gradients are computed by backpropagating through the unrolled world model, capturing the accumulated effects of dynamics parameters over multiple control steps. Identification requires no simulator evaluations, and multiple rollout windows can be processed in parallel.

\subsection{Uncertainty quantification}
Not all dynamics parameters can be reliably identified from a given hardware rollout. Large changes in predicted observations under parameter perturbations indicate informative trajectories, whereas weak or coupled parameter effects lead to poorly constrained estimates. Inspired by the Laplace approximation~\cite{mackay1992practical}, we quantify local identification uncertainty using the inverse curvature:
\begin{equation}
\Sigma=\big(H/\kappa^2+12I\big)^{-1}.
\label{eq:laplace}
\end{equation}
Here $H=\sum_w J_w^\top R^{-1}J_w$ is a Gauss--Newton curvature estimate, where $J_w$ is the Jacobian of the prediction residual in window $w$ with respect to the normalized parameters $z$, and $R$ is a diagonal matrix estimated from squared prediction residuals. The regularizer $12I$ corresponds to the precision of a Gaussian with the same covariance as independent uniform DR parameters on $[0,1]$. The temperature parameter $\kappa$ scales the curvature to mitigate overconfidence due to correlated observations and world-model prediction errors~\cite{bissiri2016general,grunwald2017inconsistency}. We normalize the curvature to a reference rollout length and calibrate $\kappa$ on simulated rollouts to target 80\,\% empirical coverage.

We refer to the resulting marginal variances $\sigma_i^2=\Sigma_{ii}$ as full Laplace and $\sigma_i^2=(H_{ii}/\kappa^2+12)^{-1}$ as diagonal Laplace~\cite{daxberger2021laplace}. The latter neglects parameter coupling and can underestimate identification uncertainty.

\subsection{Applications of WMsysID}

\textbf{Uncertainty-aware real-to-sim refinement.}
We refine DR ranges only when the estimated parameters differ from their midpoints by at least two standard deviations and satisfy the calibration criterion. Selected DR ranges are shifted toward the estimated values, subject to physical and parameter-specific constraints. The policy and world model can then be fine-tuned under the updated DR distribution.

\textbf{Online adaptive control.}
We train a dynamics-conditioned policy that observes selected DR parameter estimates $\hat z_i$ and their uncertainty indicators $u_i\in[0,1]$. During training, we perturb the ground-truth parameters with uncertainty-dependent noise and interpolate the estimates toward their DR midpoints as uncertainty increases.

During deployment, WMsysID minimizes Eq.~\eqref{eq:loss} over recent rollout windows, initializing each optimization with the previous estimate. For computational efficiency, we approximate measurement uncertainty using the diagonal curvature of the prediction loss, scaled by the fitted loss and calibrated in simulation. A scalar Kalman filter for each parameter provides filtered estimates and associated uncertainties $(\hat z_i,u_i)$ for the policy. Updates with insufficient curvature are rejected, and uncertainty is increased when prediction errors are large.

\begin{figure}[t]
\centering
\includegraphics[width=0.98\columnwidth]{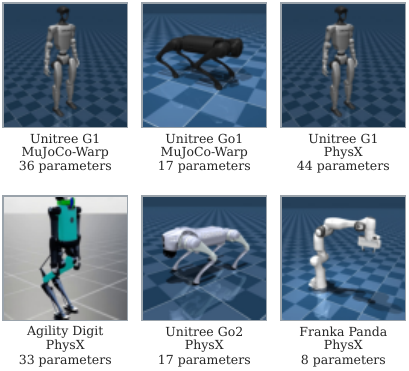}
\vspace{-4pt}
\caption{The six robot--simulator pairs used to evaluate auxiliary world models, with their numbers of DR parameters.}
\label{fig:platforms}
\vspace{-4pt}
\end{figure}

\begin{figure}[t]
\centering
\includegraphics[width=0.98\columnwidth]{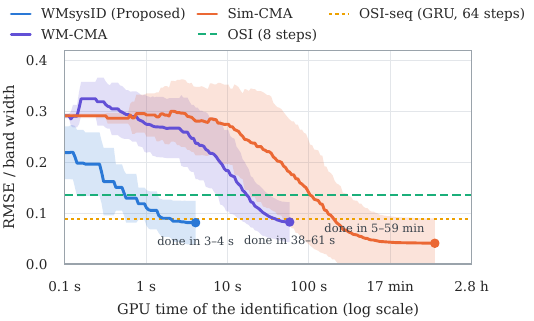}
\vspace{-4pt}
\caption{Normalized identification error versus GPU time across six robot--simulator pairs with 8 to 44 DR parameters (mean $\pm$ standard deviation). Regressor errors are shown as horizontal lines because they require no test-time optimization. Per-pair results are shown in Appendix Fig.~\ref{fig:pub-panels}.}
\label{fig:curves-pub}
\vspace{-4pt}
\end{figure}

\begin{figure}[t]
\centering
\includegraphics[width=0.98\columnwidth]{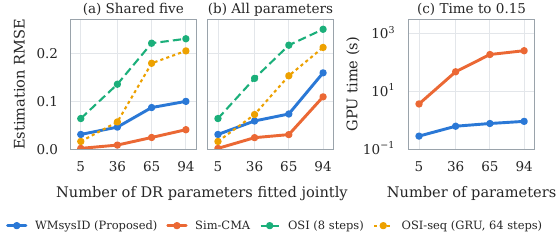}
\vspace{-4pt}
\caption{Identification scalability test of G1 in MuJoCo with nested sets of 5 to 94 DR parameters (Table~\ref{tab:scal-params}). (a) Error on the five parameters shared by every set (foot friction, base mass, base COM) after the full budget. (b) Error on all parameters of the set. (c) GPU time until the error on the five shared parameters first drops below 0.15.}
\label{fig:scaling}
\vspace{-4pt}
\end{figure}

\begin{figure}[t]
\centering
\includegraphics[width=0.98\columnwidth]{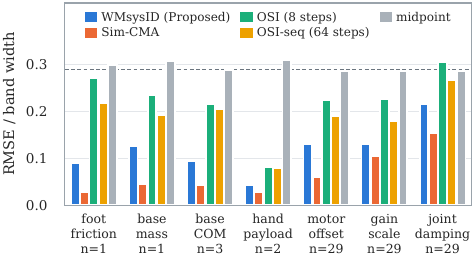}
\vspace{-4pt}
\caption{Normalized identification error by parameter group on Unitree G1 in MuJoCo when the 94 DR parameters of the scalability test are identified simultaneously. $n$ is the number of parameters in the group. The dashed line marks the expected error of the midpoint initialization (0.29).}
\label{fig:scal-groups}
\vspace{-4pt}
\end{figure}


\section{Simulation Experiments}\label{sec:sim}
We evaluate WMsysID using simulated rollouts with hidden ground-truth DR parameters to assess identification accuracy, computational efficiency, and scalability across robot platforms, simulators, and DR dimensions. We measure computation time on a single NVIDIA H200 GPU.

\subsection{Identification performance and generalizability}

\textbf{Baselines and metrics.}
We compare WMsysID with Covariance Matrix Adaptation Evolution Strategy (CMA-ES)~\cite{hansen2001completely}, a derivative-free optimizer commonly used for legged robot system identification~\cite{bjelonic2025towards,sobanbabu2025sampling}, using either the simulator (Sim-CMA) or the world model (WM-CMA). All optimization-based methods use the same recorded trajectories, prediction horizon, DR ranges, and midpoint initialization. We also compare with two regression-based methods that directly predict DR parameters from trajectory histories: an MLP regressor (OSI)~\cite{yu2017preparing} and a GRU-based sequential regressor (OSI-seq), inspired by RMA~\cite{kumar2021rma}. Identification error is measured by RMSE normalized by DR range width. Each result uses one seed.

\textbf{Reusing world models from MBRL.}
We first evaluate WMsysID using a world model conditioned on 85 DR parameters from the MBRL training of \robot, whose controller uses a pretrained SuperMimic-style decoder~\cite{liao2026supermimic}. Across 64 simulated walking rollouts, WMsysID reaches a normalized error of 0.15 in 8\,s, compared with 5.2\,h for Sim-CMA. WM-CMA achieves a similar final error but takes 12\,min, highlighting the computational benefit of gradient-based optimization beyond replacing the simulator.

Over friction, contact, mass, COM, and motor-offset parameters, WMsysID reaches a final normalized error of 0.066, compared with 0.099 for Sim-CMA. OSI and OSI-seq remain at 0.23 and 0.26 in this 85-dimensional DR space. On the released SuperMimic G1 model~\cite{liao2026supermimic}, WMsysID estimates friction and COM with normalized errors of 0.031 and 0.033 in 20\,s, while Sim-CMA achieves lower errors of 0.008 and 0.016 in 7\,min. Notably, none of the evaluated methods reliably identifies encoder biases. We further investigate how weak parameter sensitivity and coupling between dynamics parameters limit identifiability in Section~\ref{sec:ident}.

\textbf{Generalization across RL paradigms and robot platforms.}
To evaluate the generality of WMsysID beyond MBRL and across different robot morphologies, we train auxiliary world models on simulated rollouts of PPO policies across six robot--simulator pairs (Fig.~\ref{fig:platforms}): Unitree G1 and Go1 in MuJoCo-Warp~\cite{mjlab2025}, and Unitree G1, Go2, Agility Digit, and a Franka arm in PhysX via Isaac Lab~\cite{nvidia2025isaaclab}. Each auxiliary world model is trained on 2 million simulated transitions in about 1.5\,min. As shown in Fig.~\ref{fig:curves-pub}, WMsysID substantially reduces identification errors from the midpoint initialization in approximately 3\,s across all six robot--simulator pairs. Sim-CMA achieves lower final errors but requires substantially longer computation times, highlighting a trade-off between identification efficiency and accuracy. Per-pair results are shown in Appendix Fig.~\ref{fig:pub-panels}.

\begin{table}[!t]
\centering
\caption{DR parameters used in the scalability and identifiability tests.}
\label{tab:scal-params}
\footnotesize
\setlength{\tabcolsep}{3pt}
\begin{tabular}{rlrll}
\toprule
Total & Parameter block & Count & DR range & Applied as \\
\midrule
5 & foot friction & 1 & 0.3--1.2 & foot geom friction \\
  & base mass & 1 & $-1$--5\,kg & added to pelvis \\
  & base COM & 3 & $\pm0.04$\,m & added to pelvis COM \\
\midrule
36 & hand payload & 2 & 0--2\,kg & added to wrist-yaw links \\
   & motor zero offset & 29 & $\pm0.03$\,rad & added to targets \\
\midrule
65 & gain scale & 29 & 0.7--1.3$\times$ & $\times$ $k_p$ \\
94 & joint damping & 29 & 0--1\,N\,m\,s/rad & damping \\
\midrule
179 & joint friction & 29 & 0--0.3\,N\,m & friction loss \\
    & armature scale & 29 & 0.5--2$\times$ & $\times$ armature \\
    & link mass scale & 27 & $\pm30\,\%$ & of mass, other links \\
\bottomrule
\end{tabular}
\end{table}

\textbf{Scaling to high-dimensional DR.}
On Unitree G1 in MuJoCo, we grow the DR parameter set from 5 to 94 in nested blocks (Table~\ref{tab:scal-params}): the five shared parameters, then hand payload (2) and motor zero offset (29), gain scale (29), and joint damping (29). These are the parameter groups that the identifiability analysis of Section~\ref{sec:ident} finds identified or, for joint damping, weakly identified. Joint friction, armature, and link masses are not identified and are discussed there.

As shown in Fig.~\ref{fig:scaling}, the time for Sim-CMA to reach a normalized error of 0.15 on the shared parameters increases from 3.6\,s to 4.2\,min. WMsysID reaches it in under 1\,s for every set (0.28--0.91\,s): the number of Adam iterations needed increases from 50 to 100, against 5 to 300 generations for Sim-CMA, and one iteration takes 5 to 10\,ms for every set.
OSI errors increase with DR dimensionality. With 65 parameters, the error over all parameters is 0.073 for WMsysID, 0.153 for OSI-seq, and 0.217 for OSI. The error of OSI-seq on the shared parameters increases from 0.016 with 5 parameters to 0.179 with 65 and 0.205 with 94, and remains between 0.17 and 0.21 as the network size grows from 0.2 to 53 million weights (Appendix Table~\ref{tab:osiseq-size}). We hypothesize that direct regression struggles to disentangle weak and coupled parameter effects, whereas WMsysID exploits parameter sensitivity through the learned forward dynamics.

WMsysID trades final accuracy for this speed. After the full budget, Sim-CMA reaches lower errors than WMsysID on the shared parameters (0.002--0.040 versus 0.031--0.099 across the sets), which we attribute to the prediction error of the world model (Section~\ref{sec:ident}). Adding joint damping raises the error over all parameters for both methods, from 0.073 to 0.159 for WMsysID and from 0.030 to 0.109 for Sim-CMA. This suggests that joint damping is weakly constrained by the rollouts themselves and not only by the world model.

Fig.~\ref{fig:scal-groups} complements the scalability test with the accuracy of each parameter group when all 94 parameters are identified simultaneously. WMsysID remains accurate: its error is 0.04--0.13 on six of the seven groups, below the midpoint error of 0.29, and joint damping is the only weakly identified group (0.22). OSI and OSI-seq stay at 0.18--0.30 on every group except hand payload. Sim-CMA achieves the lowest error on every group because it evaluates each candidate in the ground-truth simulator, but it takes 4.2\,min to reach the error that WMsysID reaches in under 1\,s (Fig.~\ref{fig:scaling}c). Further results of this test are given in Appendix~\ref{app:details}.

\subsection{Identifiability analysis}\label{sec:ident}
We extend the 94 DR parameters of the scalability test with joint friction, armature, and link masses, and fit all 179 parameters of Table~\ref{tab:scal-params} jointly to analyze which DR parameters a rollout identifies and how reliably this can be predicted. Nine LAFAN1~\cite{harvey2020robust} clips retargeted to Unitree G1 are grouped into three motion classes: slow walking, fast locomotion, and dynamic whole-body motion. Each clip has its own tracking policy and world model. All results are evaluated on 512 simulated rollouts per clip with $N=32$ windows (5\,s of data). Details and additional results are given in Appendix~\ref{app:ident}.

\textbf{Identifiable parameter groups.}
WMsysID identifies 22 to 28 of the 179 parameters to a normalized error below 0.10 and 54 to 61 below 0.20, in the same parameter groups for every clip: hand payload (0.07--0.09), foot friction (0.11--0.12), gain scale (0.14--0.15), base COM (0.15--0.16), motor zero offset (0.16--0.17), and base mass (0.17). Joint damping is weakly identified (0.25--0.28).

\textbf{Poorly identified parameters.}
Joint friction, armature, and link masses (85 of the 179 parameters) are poorly identified under the evaluated motions and DR ranges, with errors exceeding those obtained by using the DR midpoints as the estimates.
We investigate whether world-model prediction errors account for their poor identification accuracy by replacing the recorded observations in Eq.~\eqref{eq:loss} with
\begin{equation}
    o_{k,\lambda}^n =
    h(\hat{s}_k^n(\zeta^\star))
    +\lambda\left(o_k^n-h(\hat{s}_k^n(\zeta^\star))\right),
    \quad \lambda\in[0,1],
\end{equation}
where $\lambda$ scales the prediction residual at the ground-truth dynamics parameters.
As $\lambda$ decreases from 1 (original observations) to 0 (perfectly matched world-model predictions), the normalized identification error of these three parameter groups decreases from 0.45 to 0.06, suggesting that their large identification errors are primarily attributable to world-model prediction errors.
Under the current DR ranges, these parameters have relatively small effects on the observed trajectories in simulation, and the world model captures only 20--30\,\% of their response magnitude.
Their effects on the predicted observations are therefore easily overshadowed by world-model prediction errors.
As a result, the optimization may substantially alter these parameters to reduce the prediction loss rather than recover their true values.

\begin{figure}[t]
\centering
\includegraphics[width=0.98\columnwidth]{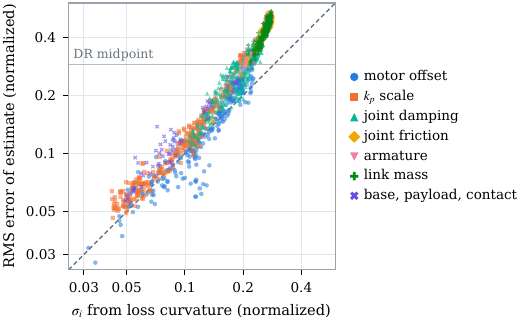}
\vspace{-4pt}
\caption{Uncertainty from the loss curvature versus actual error of WMsysID on Unitree G1 with 179 DR parameters. Each point is one DR parameter on one motion clip (nine clips, 1{,}611 points). Horizontal axis: $\sigma_i$ from \eqref{eq:laplace}. Vertical axis: error of the estimate $\hat z_i$. Both are RMS values over 256 held-out rollouts in normalized coordinates, where 1 is the width of the DR range. The dashed diagonal marks equality. The horizontal line is the error of using the DR midpoint as the estimate (0.289), which is also the upper bound of $\sigma_i$.}
\label{fig:ident-scatter}
\vspace{-4pt}
\end{figure}

\textbf{Detecting unreliable parameter estimates.}
Increasing the amount of identification data yields little improvement for these three parameter groups: with 20\,s instead of 5\,s of data per rollout, their error remains above the midpoint error. This motivates assessing identification reliability rather than treating all parameter estimates as accurate.
Our curvature-based uncertainty quantification in Eq.~\eqref{eq:laplace} provides a means of detecting poorly constrained parameters without access to ground truth: a parameter that can be changed without changing the predictions has a small curvature and thus a large uncertainty $\sigma_i$.
We express all quantities in the normalized coordinates $z_i=(\zeta_i-\zeta_i^{\mathrm{lo}})/(\zeta_i^{\mathrm{hi}}-\zeta_i^{\mathrm{lo}})$, where $\zeta_i^{\mathrm{lo}}$ and $\zeta_i^{\mathrm{hi}}$ are the bounds of the DR range of parameter $i$. Because Eq.~\eqref{eq:laplace} includes the precision of the uniform DR distribution, $\sigma_i\le 1/\sqrt{12}=0.289$, which equals the error of using the DR midpoint as the estimate.
For each parameter $i$ and clip $c$, Fig.~\ref{fig:ident-scatter} compares the predicted uncertainty with the actual error, both as RMS values over the 256 held-out evaluation rollouts $r$:
\begin{equation}
x_{ci}=\Big(\tfrac{1}{256}\sum_{r}\sigma_{cri}^2\Big)^{1/2},\quad
y_{ci}=\Big(\tfrac{1}{256}\sum_{r}\big(\hat z_{cri}-z_{ri}\big)^2\Big)^{1/2},
\label{eq:ident-scatter}
\end{equation}
where $\hat z_{cri}$ is the estimate and $z_{ri}$ is the ground truth. We use a single $\kappa$ for all clips (Appendix~\ref{app:ident}). The error increases consistently with the uncertainty. Most parameters in these three groups exhibit an RMS identification uncertainty above 0.25, close to its upper bound, whereas no parameter in the remaining groups exceeds this threshold across the evaluated motions. The uncertainty therefore flags unidentified parameters, although near its upper bound it does not indicate the size of their error.
Given their poor identification accuracy, we restrict the scalability test to the remaining 94 parameters.

\begin{figure}[t]
\centering
\includegraphics[width=0.98\columnwidth]{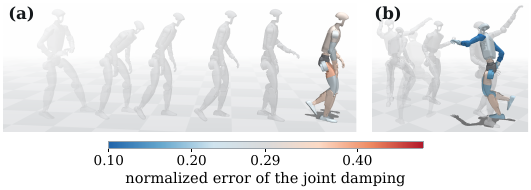}
\vspace{-4pt}
\caption{Two motions of the same simulated robot: (a) slow walking and (b) whole-body dance. Poses are shown every 2\,s over a 10\,s rollout, with the last pose in color. Each link is colored by the normalized identification error of the damping of the joint that drives it (RMS over 512 held-out rollouts, $N=32$); gray corresponds to the error of using the DR midpoint as the estimate (0.29). The dance identifies the shoulder and elbow damping (0.12 versus 0.25 for walking), whereas the error over all 179 parameters is 0.34 for both motions.}
\label{fig:ident-motion}
\vspace{-4pt}
\end{figure}

\begin{table}[!t]
\centering
\caption{Coupling between DR parameter groups on Unitree G1: \wmkey{} (upper triangle) and \simkey{} (lower triangle). Darker shading indicates stronger coupling.}
\label{tab:coupling-groups}
\scriptsize
\setlength{\tabcolsep}{2.2pt}
\renewcommand{\arraystretch}{1.1}
\begin{tabular}{@{}l*{10}{c}@{\hspace{4pt}}cc}
\toprule
 & I & II & III & IV & V & VI & VII & VIII & IX & X & \multicolumn{2}{c}{intra-group} \\
\midrule
I foot fric. & \cellcolor{gray!15} & \cellcolor{wmc!14}0.18 & \cellcolor{wmc!5}0.06 & \cellcolor{wmc!3}0.04 & \cellcolor{wmc!8}0.10 & \cellcolor{wmc!12}0.15 & \cellcolor{wmc!9}0.11 & \cellcolor{wmc!22}0.27 & \cellcolor{wmc!9}0.11 & \cellcolor{wmc!14}0.18 & -- & -- \\
II base mass & \cellcolor{simc!8}0.10 & \cellcolor{gray!15} & \cellcolor{wmc!48}0.60 & \cellcolor{wmc!6}0.08 & \cellcolor{wmc!29}0.36 & \cellcolor{wmc!9}0.11 & \cellcolor{wmc!8}0.10 & \cellcolor{wmc!13}0.16 & \cellcolor{wmc!30}0.38 & \cellcolor{wmc!49}0.61 & -- & -- \\
III base COM & \cellcolor{simc!1}0.01 & \cellcolor{simc!16}0.20 & \cellcolor{gray!15} & \cellcolor{wmc!11}0.14 & \cellcolor{wmc!60}0.75 & \cellcolor{wmc!10}0.12 & \cellcolor{wmc!6}0.08 & \cellcolor{wmc!12}0.15 & \cellcolor{wmc!49}0.61 & \cellcolor{wmc!36}0.45 & \cellcolor{wmc!50}0.63 & \cellcolor{simc!34}0.43 \\
IV payload & \cellcolor{simc!2}0.03 & \cellcolor{simc!9}0.11 & \cellcolor{simc!14}0.17 & \cellcolor{gray!15} & \cellcolor{wmc!31}0.39 & \cellcolor{wmc!10}0.13 & \cellcolor{wmc!10}0.12 & \cellcolor{wmc!11}0.14 & \cellcolor{wmc!29}0.36 & \cellcolor{wmc!47}0.59 & \cellcolor{wmc!4}0.05 & \cellcolor{simc!2}0.02 \\
V motor off. & \cellcolor{simc!2}0.03 & \cellcolor{simc!9}0.11 & \cellcolor{simc!42}0.52 & \cellcolor{simc!22}0.27 & \cellcolor{gray!15} & \cellcolor{wmc!6}0.08 & \cellcolor{wmc!4}0.05 & \cellcolor{wmc!7}0.09 & \cellcolor{wmc!26}0.32 & \cellcolor{wmc!33}0.41 & \cellcolor{wmc!22}0.28 & \cellcolor{simc!12}0.15 \\
VI joint fric. & \cellcolor{simc!1}0.01 & \cellcolor{simc!2}0.03 & \cellcolor{simc!2}0.03 & \cellcolor{simc!6}0.07 & \cellcolor{simc!6}0.07 & \cellcolor{gray!15} & \cellcolor{wmc!52}0.65 & \cellcolor{wmc!8}0.10 & \cellcolor{wmc!33}0.41 & \cellcolor{wmc!8}0.10 & \cellcolor{wmc!7}0.09 & \cellcolor{simc!10}0.12 \\
VII joint damp. & \cellcolor{simc!3}0.04 & \cellcolor{simc!5}0.06 & \cellcolor{simc!4}0.05 & \cellcolor{simc!8}0.10 & \cellcolor{simc!6}0.07 & \cellcolor{simc!36}0.45 & \cellcolor{gray!15} & \cellcolor{wmc!7}0.09 & \cellcolor{wmc!47}0.59 & \cellcolor{wmc!8}0.10 & \cellcolor{wmc!7}0.09 & \cellcolor{simc!5}0.06 \\
VIII armature & \cellcolor{simc!3}0.04 & \cellcolor{simc!5}0.06 & \cellcolor{simc!3}0.04 & \cellcolor{simc!5}0.06 & \cellcolor{simc!6}0.08 & \cellcolor{simc!11}0.14 & \cellcolor{simc!7}0.09 & \cellcolor{gray!15} & \cellcolor{wmc!13}0.16 & \cellcolor{wmc!10}0.13 & \cellcolor{wmc!9}0.11 & \cellcolor{simc!13}0.16 \\
IX $k_p$ & \cellcolor{simc!5}0.06 & \cellcolor{simc!17}0.21 & \cellcolor{simc!35}0.44 & \cellcolor{simc!21}0.26 & \cellcolor{simc!14}0.18 & \cellcolor{simc!9}0.11 & \cellcolor{simc!22}0.27 & \cellcolor{simc!5}0.06 & \cellcolor{gray!15} & \cellcolor{wmc!22}0.28 & \cellcolor{wmc!12}0.15 & \cellcolor{simc!6}0.08 \\
X link mass & \cellcolor{simc!5}0.06 & \cellcolor{simc!28}0.35 & \cellcolor{simc!17}0.21 & \cellcolor{simc!26}0.33 & \cellcolor{simc!14}0.18 & \cellcolor{simc!11}0.14 & \cellcolor{simc!8}0.10 & \cellcolor{simc!9}0.11 & \cellcolor{simc!8}0.10 & \cellcolor{gray!15} & \cellcolor{wmc!59}0.74 & \cellcolor{simc!52}0.65 \\
\bottomrule

\end{tabular}
\end{table}

\textbf{Effect of the motion.}
The motion determines which joints are identified, not how many parameters are identified in total. The error over all 179 parameters is nearly the same for the three motion classes, whereas the accuracy of each parameter follows the excitation of the corresponding joint (Fig.~\ref{fig:ident-motion}). Motions with arm movement improve the identification of arm joint parameters and hand payloads, while slow walking best identifies the parameters of leg joints.

\textbf{Parameter coupling.}
Weak sensitivity is not the only limitation: two parameters whose changes produce proportional changes in the predicted observations cannot be identified separately. Let $S=\sum_w J_w^\top J_w$, where $J_w$ is the Jacobian of the predicted observations of window $w$ with respect to $z$, with each observation channel scaled by $W$ as in Eq.~\eqref{eq:loss}. We measure the coupling between parameters $i$ and $j$ by
\begin{equation}
\gamma_{ij}=\frac{S_{ij}}{\sqrt{S_{ii}\,S_{jj}}},
\label{eq:coupling}
\end{equation}
the cosine between the sensitivities of all windows to $z_i$ and $z_j$. Unlike the curvature, $\gamma_{ij}$ does not depend on the magnitude of either sensitivity. If two parameters are estimated alone, a coupling $\gamma$ increases each standard deviation by $1/\sqrt{1-\gamma^2}$. 

Table~\ref{tab:coupling-groups} reports, for each pair of parameter groups, the typical largest $|\gamma_{ij}|$ between a parameter of one group and any parameter of the other, evaluated at the ground-truth parameters and averaged over the held-out rollouts. Its intra-group columns give the coupling between different parameters of the same group (Appendix~\ref{app:ident}). Strong coupling occurs among base mass, base COM, motor zero offsets, gain scale, and link masses, and between joint friction, joint damping, and gain scale (also within a single joint; Appendix Table~\ref{tab:coupling-joints}). A rollout therefore provides limited information to identify these parameters independently. Comparing the two triangles of Table~\ref{tab:coupling-groups}, the world model reproduces the coupling pattern of the simulator but generally with larger coefficients. This suggests that the world model partly blends the effects of these parameters from training. The coupling of the world model nevertheless predicts which estimation errors occur together: for strongly coupled pairs ($|\gamma_{ij}|>0.3$), the predicted and measured error correlations agree with a correlation coefficient of 0.93.

\begin{figure*}[!t]
\centering
\includegraphics[width=0.98\textwidth]{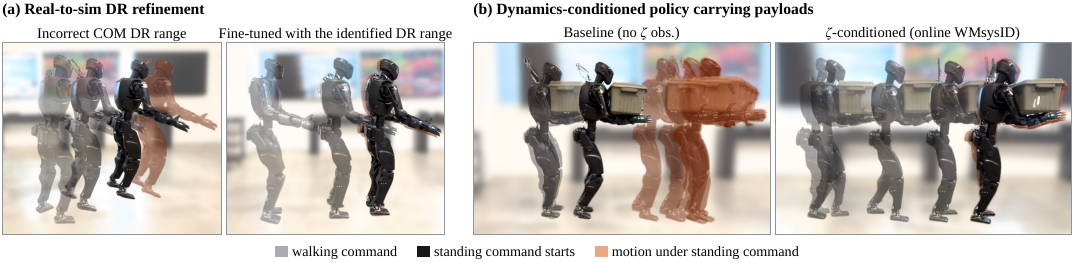}
\vspace{-4pt}
\caption{Two downstream applications of WMsysID. (a) An incorrect trunk center-of-mass (COM) DR range leads to forward leaning and unstable walking. Refining the DR range using 6\,min of hardware data and fine-tuning the policy reduces foot dragging during walking and unwanted stepping after stopping. (b) Online identification provides privileged dynamics information, such as hand payload masses, to the policy, improving stability when carrying payloads. Quantitative results are presented in Tables~\ref{tab:dr-iteration} and~\ref{tab:zeta-policy}, respectively.}
\label{fig:hw-overlay}
\vspace{-4pt}
\end{figure*}

\section{Hardware Experiments}
We evaluate two downstream applications of WMsysID: uncertainty-aware DR refinement and online adaptive control.

\textbf{Experimental platform and policy training.}
Our hardware platform is \robot, a full-size humanoid with 27 actuated joints. The policies follow the SuperMimic training paradigm~\cite{liao2026supermimic}, with an encoder conditioned on base velocity commands and upper-body motions. During deployment, we command base velocities while maintaining the upper body in a nominal or payload-carrying pose.

\textbf{Evaluation protocol and metrics.}
For policy evaluation in both applications, we collect 5\,min of hardware data per condition under varied joystick velocity commands, repeatedly transitioning between walking and standing. We measure unwanted stepping and body lean after each stop, and RMS leg torque and yaw velocity error during forward walking ($\geq 0.20$\,m/s). All metrics are computed from onboard encoder and IMU data without external motion capture. Stepping is the percentage of time the legs move under zero-velocity commands, and torque refers to the commanded PD torque $k_p(q^{\mathrm{des}}-q)-k_d\dot{q}$.

\subsection{Uncertainty-aware real-to-sim refinement}\label{sec:hw}

\textbf{Hardware validation.}
To evaluate DR refinement, we deliberately shift the trunk COM offset range along the $x$-axis from near zero to $[-0.12,-0.04]$\,m during initial policy training, resulting in forward leaning and unstable walking on hardware (Fig.~\ref{fig:hw-overlay}a).
We collect a separate 6\,min walking rollout for system identification and compare three DR refinement methods: point estimates (direct optimization results without uncertainty quantification), full Laplace, and diagonal Laplace. Each policy is then fine-tuned under its updated DR distribution. The initial policy evaluated in simulation within its original training ranges serves as an oracle reference.

\textbf{Uncertainty calibration.}\label{sec:kappa}
Calibration of $\kappa$ on 64 simulated rollouts improves empirical coverage from 4--8\,\% to approximately 80\,\%. Full and diagonal Laplace achieve 83\,\% and 72\,\% coverage for mass and COM parameters, respectively. DR refinement is restricted to parameter groups with at least 75\,\% coverage.
The calibrated values are $\kappa=30$ for full Laplace and $\kappa=88$ for diagonal Laplace.

\textbf{Results.}
WMsysID identifies the trunk COM offset near the upper boundary of the initial DR range, indicating the need to shift the range. The point-estimate, full-Laplace, and diagonal-Laplace methods update 45, 11, and 4 of the 78 DR ranges, respectively. Point-estimate refinement modifies many parameters without assessing their identification reliability, whereas full Laplace selectively updates well-constrained parameters, including the trunk COM. Diagonal Laplace neglects parameter coupling and fails the calibration criterion for mass and COM parameters, leaving the trunk COM range unchanged.
Refitting the same rollout with a world model trained on a wider DR range places the trunk COM offset at $+2.6$ to $+2.9$\,cm. Appendix Fig.~\ref{fig:band-ladder} shows the DR ranges on which the three methods differ.

As shown in Fig.~\ref{fig:hw-overlay}a and Table~\ref{tab:dr-iteration}, full Laplace reduces unwanted stepping from 24.9\,\% to 5.9\,\% and RMS leg torque during forward walking from 31.3 to 22.4\,N\,m. Point-estimate refinement achieves a similar reduction in stepping but retains higher walking torque (30.4\,N\,m) and more frequent foot dragging. Diagonal Laplace yields little improvement. These results highlight the importance of accounting for identification uncertainty and parameter coupling in DR refinement.

\textbf{Role of the uncertainty estimate.}
The three methods start from the same estimates and differ only in which DR ranges they update, so the differences in Table~\ref{tab:dr-iteration} come from this selection. For poorly constrained parameters, the optimization can move an estimate far from its true value to reduce the prediction loss (Section~\ref{sec:ident}), and point-estimate refinement re-centers the DR range on such estimates. This is a plausible cause of its higher walking torque, although we cannot confirm it without ground-truth parameters. Diagonal Laplace fails in the opposite direction: by ignoring the parameter coupling measured in Table~\ref{tab:coupling-groups}, it yields intervals that are too narrow for the mass and COM parameters, and the trunk COM range is excluded from refinement.

\begin{table}[!t]
\centering
\caption{Hardware performance with DR refinement.}
\label{tab:dr-iteration}
\footnotesize
\setlength{\tabcolsep}{4pt}
\begin{tabular}{lcccc}
\toprule
 & \multicolumn{2}{c}{Standing command} & \multicolumn{2}{c}{Forward walking} \\
\cmidrule(lr){2-3}\cmidrule(lr){4-5}
 & Stepping\,$\downarrow$ & Lean & Torque\,$\downarrow$ & Yaw err.\,$\downarrow$ \\
 & (\%) & ($^\circ$) & (N\,m) & (rad/s) \\
\midrule
Initial shifted DR & 24.9 & 8.4 & 31.3 & 0.32 \\
Point estimate & \textbf{5.6} & 8.7 & \underline{30.4} & \underline{0.22} \\
Diagonal Laplace & 24.4 & 8.6 & 32.9 & 0.32 \\
Full Laplace & \underline{5.9} & 5.6 & \textbf{22.4} & \textbf{0.15} \\
\midrule
Oracle in sim & 4.5 & 7.5 & 24.0 & 0.16 \\
\bottomrule

\end{tabular}
\vspace{-8pt}
\end{table}

\subsection{Online identification and dynamics-conditioned control}
\textbf{Online identification.}
We evaluate online WMsysID by estimating floor friction and hand payloads. Each online update uses the most recent 10\,s of data and takes an average of 2.46\,s on three CPU cores of the onboard NVIDIA Jetson AGX Thor, running asynchronously with the 50\,Hz control loop.
Fig.~\ref{fig:hw-sessions} illustrates the identification of hand payloads and floor friction on hardware. Full Laplace estimates payload differences of 1.42 and 0.51\,kg, compared with measured masses of 1.36 and 0.50\,kg, respectively. The estimated friction increases from 0.35--0.43 on the lab floor to 0.69 on a high-friction mat.
Payload estimates take one to three minutes to converge, due to the conservative optimization step size chosen for stable deployment. Appendix~\ref{app:online} details the online estimator.

\textbf{Dynamics-conditioned control.}
On hardware, we evaluate \robot carrying a crate under three conditions: a baseline policy without parameter observations, a dynamics-conditioned policy receiving fixed midpoint estimates ($\zeta_0$ with $u_i=1$), and the same dynamics-conditioned policy receiving online WMsysID estimates. 
In simulation, the dynamics-conditioned policy carrying 2.9\,kg per hand keeps stepping forward when given the DR midpoint and remains in place when given the true parameters (median base displacement of 1.03\,m versus 0.04\,m over 16 rollouts of 27\,s; Fig.~\ref{fig:teaser}, right).

As shown in Table~\ref{tab:zeta-policy}, online identification reduces unwanted stepping to 19.0\,\%, compared with 32.2\,\% using midpoint estimates and 34.6\,\% without parameter observations, while also reducing walking torque and yaw velocity error. These preliminary results suggest that online identification improves policy adaptation to payload changes, particularly in maintaining balance after stopping (Fig.~\ref{fig:hw-overlay}b).

\begin{table}[!t]
\centering
\caption{Hardware performance with online system identification.}
\label{tab:zeta-policy}
\footnotesize
\setlength{\tabcolsep}{3pt}
\begin{tabular}{lcccc}
\toprule
 & \multicolumn{2}{c}{Standing command} & \multicolumn{2}{c}{Forward walking} \\
\cmidrule(lr){2-3}\cmidrule(lr){4-5}
 & Stepping\,$\downarrow$ & Lean & Torque\,$\downarrow$ & Yaw err.\,$\downarrow$ \\
 & (\%) & ($^\circ$) & (N\,m) & (rad/s) \\
\midrule
Baseline (no $\zeta$ obs.) & 34.6 & 6.4 & 31.1 & 0.29 \\
$\zeta$-conditioned (initial guess $\zeta_0$) & \underline{32.2} & 6.4 & \underline{29.2} & \underline{0.27} \\
$\zeta$-conditioned (online WMsysID) & \textbf{19.0} & 5.5 & \textbf{26.1} & \textbf{0.23} \\
\bottomrule

\end{tabular}
\vspace{-8pt}
\end{table}

\section{Conclusion}
WMsysID repurposes a differentiable world model for efficient and scalable system identification. Our simulation experiments demonstrate that gradient-based identification achieves useful accuracy within seconds across diverse robot platforms, even in high-dimensional DR spaces. Through an extensive identifiability analysis of humanoid dynamics parameters, we find that the limited ability of the world model to capture subtle changes in robot dynamics constrains the identification accuracy of certain joint and link properties. Nevertheless, we demonstrate that the curvature of the prediction loss provides a meaningful measure of identification uncertainty, allowing us to detect poorly identifiable parameters without access to ground truth.

On humanoid hardware, we demonstrate that WMsysID can accurately estimate parameters such as hand payloads through online identification. Our uncertainty-aware DR refinement experiments demonstrate the potential of WMsysID to facilitate real-to-sim iteration for reducing the sim-to-real gap. Furthermore, its computational efficiency enables continuously updated dynamics parameter estimates to serve as privileged observations for a dynamics-conditioned policy, improving its adaptation to changing physical conditions.



\setlength{\bibsep}{0pt plus 0.3ex}
\bibliographystyle{plainnat}
\bibliography{references}

\clearpage
\appendix

\subsection{Identification and baselines}\label{app:details}
\textbf{WMsysID.} Each rollout provides $N=32$ windows of $K=8$ control steps (0.16\,s at 50\,Hz). WMsysID runs 600 Adam iterations with step size 0.1 and $c=200$, starting from the DR midpoint, and all test rollouts are optimized in one batch. A smooth $\rho_c$ is required: with a hard cap $\min(x,c)$, windows that start above the cap have zero gradient.

\textbf{Baselines.} Sim-CMA and WM-CMA use CMA-ES with a population of 24 and an initial step size of 0.5 in normalized coordinates, following~\cite{bjelonic2025towards}, and return the best evaluated candidate. Sim-CMA runs 1{,}500 generations on \robot and in the scalability test, and 800 on the six robot--simulator pairs; WM-CMA runs 1{,}500 and 300 generations, respectively. Before each Sim-CMA run, we verify that replaying the test windows with the ground-truth parameters gives a near-zero loss. OSI is an MLP ($3\times1024$) that maps one 8-step window of observations and actions to the DR parameters. OSI-seq is a two-layer GRU over 64 steps (1.3\,s). Both are trained on simulated rollouts that exclude the test rollouts, and their estimates are averaged over the windows of a rollout.

\textbf{World models.} The \robot world model is a three-layer MLP of width 2048 from MBRL training, conditioned on 85 DR parameters: floor friction (1), joint zero offsets (29), mass and COM offsets of the pelvis, torso, wrists, and hands (24, with the hand mass as payload), foot contact time constant and damping ratio (2), motor target offsets (27), and command and sensor delays (2). The test set contains 64 simulated walking rollouts of 24\,s under random velocity commands. The SuperMimic G1 model ($3\times2048$) is conditioned on 33 parameters: foot friction, torso COM, and a per-joint encoder bias~\cite{liao2026supermimic}; we train the released tracking configuration on one LAFAN1~\cite{harvey2020robust} clip and identify 64 held-out rollouts. Each auxiliary world model ($3\times1024$) is trained on 2 million transitions collected from 4{,}096 parallel environments with different DR parameters (8 to 44 parameters: foot friction, base mass and COM offset, end-link payloads, and motor zero offsets), with 64 environments held out for testing. In the scalability test, each level uses its own rollouts and world model.

\begin{figure*}[!t]
\centering
\includegraphics[width=0.98\textwidth]{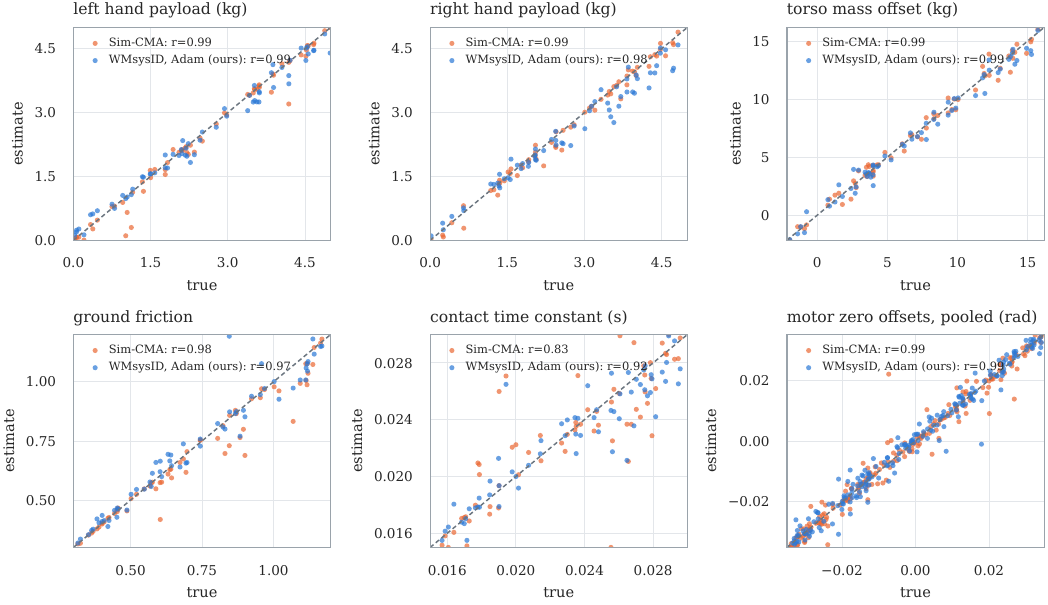}
\vspace{-4pt}
\caption{Estimated versus ground-truth parameters on \robot, one point per test rollout. The axes span the DR range, and the dashed diagonal indicates perfect identification.}
\label{fig:scatter-mk1}
\vspace{-4pt}
\end{figure*}

\begin{figure*}[!t]
\centering
\includegraphics[width=0.98\textwidth]{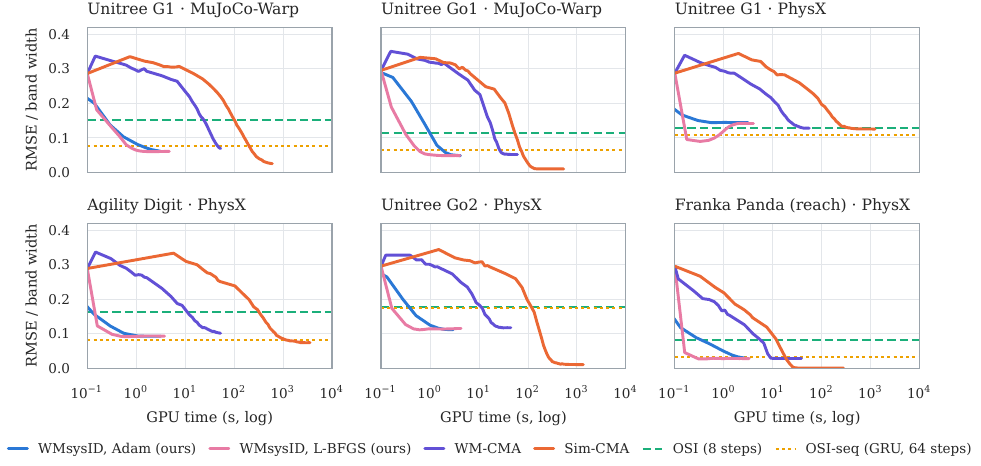}
\vspace{-4pt}
\caption{Normalized identification error versus GPU time for each of the six robot--simulator pairs averaged in Fig.~\ref{fig:curves-pub}, including an L-BFGS variant of WMsysID.}
\label{fig:pub-panels}
\vspace{-4pt}
\end{figure*}

\textbf{Additional results.} Fig.~\ref{fig:scatter-mk1} compares estimated and ground-truth parameters on \robot, and Fig.~\ref{fig:pub-panels} shows the results of each robot--simulator pair.
Table~\ref{tab:osiseq-size} varies the network size of OSI-seq in the scalability test with 36, 65, and 94 DR parameters. It reports the normalized error on the five shared parameters (Core), on all parameters of the set (All), and on the last training batch (Train). Weights are in millions, and $\ast$ marks the size used in the other experiments.

\textbf{Scalability test.} Over all parameters of the set, the final errors are 0.002--0.109 for Sim-CMA and 0.031--0.159 for WMsysID. When joint damping is added, its own error is 0.215 for WMsysID and 0.154 for Sim-CMA, and for WMsysID the errors of gain scale and motor zero offset increase from 0.045 and 0.093 to 0.130. The GPUs in this test were shared with other jobs, which affects the computation time of WMsysID: an earlier run of the 36-parameter set reached 0.15 in 0.29\,s instead of 0.62\,s, with the same number of iterations.

\begin{table}[!t]
\centering
\caption{Effect of OSI-seq network size in the scalability test.}
\label{tab:osiseq-size}
\footnotesize
\setlength{\tabcolsep}{2.2pt}
\resizebox{\columnwidth}{!}{%
\begin{tabular}{lrr|rrr|rrr|rrr}
\toprule
 & & & \multicolumn{3}{c|}{36 parameters} & \multicolumn{3}{c|}{65 parameters} & \multicolumn{3}{c}{94 parameters} \\
Hidden & Layers & Weights & Core & All & Train & Core & All & Train & Core & All & Train \\
\midrule
128 & 2 & 0.2 & 0.070 & 0.086 & 0.099 & 0.183 & 0.161 & 0.154 & 0.195 & 0.205 & 0.192 \\
256 & 2 & 0.9 & 0.055 & 0.072 & 0.069 & 0.168 & 0.154 & 0.105 & 0.185 & 0.210 & 0.136 \\
512$^\ast$ & 2 & 3.4 & 0.055 & 0.073 & 0.040 & 0.179 & 0.153 & 0.057 & 0.205 & 0.212 & 0.068 \\
1024 & 2 & 13.2 & 0.055 & 0.084 & 0.020 & 0.173 & 0.154 & 0.024 & 0.189 & 0.216 & 0.028 \\
1024 & 3 & 19.6 & -- & -- & -- & 0.195 & 0.177 & 0.020 & 0.209 & 0.226 & 0.022 \\
2048 & 2 & 52.7 & 0.062 & 0.098 & 0.010 & 0.186 & 0.160 & 0.014 & 0.194 & 0.214 & 0.014 \\
\bottomrule

\end{tabular}}
\end{table}

\subsection{Uncertainty calibration and DR refinement}\label{app:uq}
\begin{figure*}[!t]
\centering
\includegraphics[width=0.98\textwidth]{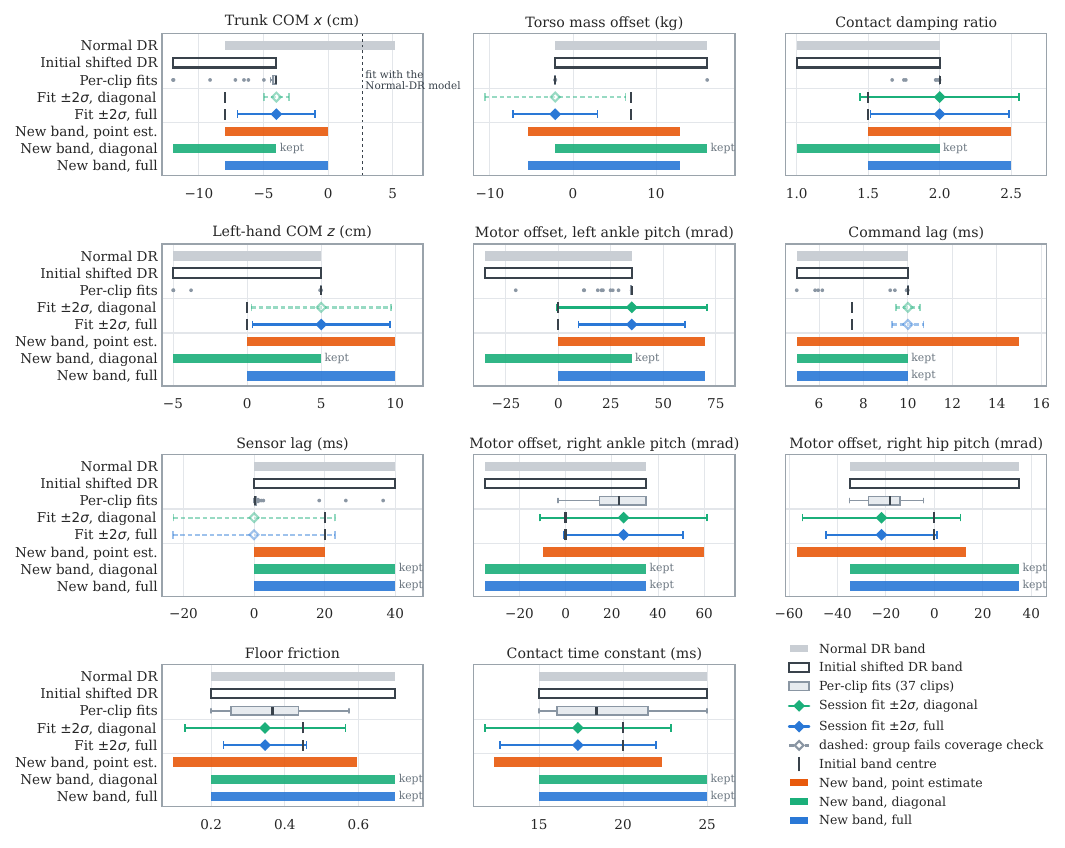}
\vspace{-4pt}
\caption{DR refinement on the hardware rollout of the initial policy, for the parameters on which the three methods differ. Each panel shows the nominal and initial shifted DR ranges, the estimates on individual clips, the estimate on the full rollout with $\pm2\sigma$ of each Laplace variant, and the refined DR range of each method (``kept'': unchanged). Dashed intervals belong to parameter groups that fail the calibration criterion. The first five panels are refined by full Laplace but not by diagonal Laplace; the others are refined only by point estimates.}
\label{fig:band-ladder}
\vspace{-4pt}
\end{figure*}

We calibrate $\kappa$ on 64 simulated rollouts of 24\,s with DR parameters sampled from the training ranges, such that the pooled 80\,\% intervals, $|\hat z_i-z_i|<1.28\,\sigma_i$, achieve 80\,\% empirical coverage. The curvature $H$ of a longer hardware rollout is rescaled to the number of windows in one calibration rollout. A DR range is refined when $|\hat z_i-\tfrac12|\ge2\sigma_i$ and its parameter group reaches at least 75\,\% coverage. The range is re-centered on an estimate in its interior and extended beyond the boundary when the estimate lies at a range boundary. Point-estimate refinement applies the same update to every parameter except the joint zero offsets. Each policy is fine-tuned from the initial policy for 2{,}000 iterations under its updated DR distribution. Fig.~\ref{fig:band-ladder} shows the DR refinement on hardware for the parameters on which the three methods differ.

\subsection{Online estimator and dynamics-conditioned policy}\label{app:online}
\textbf{Policy training.} For each selected parameter, the policy observes $\hat z_i=(1-u_i)\,\mathrm{clip}(z_i+\epsilon_i,0,1)+\tfrac12u_i$ with $\epsilon_i\sim\mathcal{N}(0,(0.05+0.25u_i)^2)$, where $z_i$ is the ground-truth normalized parameter. With $u_i=1$, the observation is the DR midpoint. The deployed policy observes floor friction (DR range 0.2--0.7) and the payload of each hand (0--2.9\,kg).

\textbf{Online estimator.} The estimator keeps the most recent 10\,s of observations and executed actions. At each update, it samples 64 windows of $K=8$ steps that start where the robot is moving (RMS joint velocity above 0.15\,rad/s over 1\,s) and takes 8 Adam steps from the previous estimate. The resulting estimate and its variance form the measurement of a scalar Kalman filter per parameter with a slow random walk. If the fitted loss exceeds a threshold set in simulation, every $u_i$ is reset to 1. The loss and its gradient are exported as one computation graph and run with ONNX Runtime on the CPU of the onboard computer. One update requires 12 evaluations (8 Adam steps and 4 for the curvature) and adds 170\,MB of memory. Because the world-model rollout replays the executed actions, the estimate remains valid while the policy acts on it.

\textbf{Hardware metrics.} Stepping is the percentage of time the RMS leg joint velocity exceeds 0.15\,rad/s, evaluated from 2\,s after each stop. Lean is the base pitch from the measured gravity direction. Torque and yaw velocity error are RMS values over 1\,s windows of forward walking, with torque computed over the 12 leg joints. For the dynamics-conditioned policy, stepping is evaluated 2--8\,s after each stop (61, 35, and 34 stops with online estimates, midpoint estimates, and the baseline). Resampling whole stops gives stepping differences of $-13.2$ points (95\,\% interval $-26.8$ to $-0.4$) relative to midpoint estimates and $-15.5$ points ($-30.0$ to $-1.4$) relative to the baseline; the corresponding walking torque differences are $-3.2$\,N\,m ($-8.4$ to $+1.8$) and $-5.1$\,N\,m ($-9.8$ to $-0.2$).

\subsection{Identifiability analysis}\label{app:ident}
\textbf{Setup.} The nine LAFAN1 clips are three slow walking, three fast locomotion, and three dynamic whole-body clips. For each clip we collect 4{,}096 simulated rollouts of 10\,s with the 179 DR parameters of Table~\ref{tab:scal-params} sampled uniformly, train the world model on 3{,}584 of them, and evaluate on the remaining 512. Tracking a clip with a single policy trained on all nine clips gives the same per-parameter errors (correlation 0.98--0.99), so the differences between motion classes are caused by the motion and not by the policy.

\textbf{Number of trials.} Each of the 4{,}096 simulated robots has all 179 parameters drawn independently and uniformly over their DR ranges, with the same 4{,}096 draws for every clip, so each held-out robot has the same parameter configuration across all nine motions. WMsysID and the midpoint estimate are evaluated on all 512 held-out robots of each clip, which gives $9\times512$ identifications of 179 parameters. The midpoint estimate has a measured error of 0.289 on these draws, as expected for uniformly distributed ground truth ($1/\sqrt{12}$). The reliability test of Fig.~\ref{fig:ident-scatter} uses the first 256 held-out robots to choose $\kappa$ and the other 256 for evaluation. Errors by motion class are RMS values over the held-out robots and the three clips of the class.

\textbf{Choice of $\kappa$.} In this study $\kappa$ is not set by the coverage criterion of Appendix~\ref{app:uq}. For each clip, $\kappa$ is chosen to minimize the Gaussian negative log-likelihood of the ground truth on the first 256 held-out rollouts, which gives $\kappa=5.5$--7.6. The likelihood is evaluated for the posterior $\mathcal{N}(\mu,\Sigma)$ with $\Sigma$ from \eqref{eq:laplace} and mean $\mu=\tfrac12\mathbf{1}+\Sigma\,(H/\kappa^2)\,(\hat z-\tfrac12\mathbf{1})$, which is the estimate shrunk toward the midpoint of the DR range along directions of small curvature. Fig.~\ref{fig:ident-scatter} uses for each clip the median $\kappa$ of the other eight clips, which is 5.97 for every clip. On the 256 evaluation rollouts, the 80\,\% intervals around $\mu$ cover the ground truth in 25--33\,\% of the cases with $\kappa=1$, in 73--75\,\% with the $\kappa$ of the clip, and in 71--76\,\% with the $\kappa$ of the other clips. The same intervals around $\hat z$ cover it in 63--64\,\% with the $\kappa$ of the clip. Using $\mu$ instead of $\hat z$ reduces the error over all 179 parameters from 0.33--0.35 to 0.22--0.24 and returns the three unidentified groups to the midpoint error.

\textbf{Uncertainty and error.} Fig.~\ref{fig:ident-scatter} uses $\sigma_i$ from \eqref{eq:laplace} at the estimate of every clip and held-out rollout, with $\kappa=5.97$. The term $12I$ in \eqref{eq:laplace} is the precision of a uniform distribution over the DR range, so $\sigma_i=0.289$ when the rollout carries no information on parameter $i$. The rank correlation between $x_{ci}$ and $y_{ci}$ is 0.97 over all 1{,}611 points and 0.97--0.98 within each clip. For the 249 points with $\sigma_i<0.10$, the error is below 0.14 in every case and exceeds $\sigma_i$ by 14\,\% at the median. For $\sigma_i$ in 0.10--0.20 and 0.20--0.25 (482 and 252 points), the median ratio of error to $\sigma_i$ is 1.20 and 1.48. The 628 points with $\sigma_i>0.25$ all belong to joint friction, armature, and link masses, and their error is above the midpoint error in every case (RMS 0.47). In this range $\sigma_i$ is close to its upper bound (at most 0.277).

\textbf{Effect of the motion.} The normalized error over all 179 parameters is 0.337, 0.342, and 0.346 for slow walking, fast locomotion, and dynamic whole-body motion. The error of the arm joint damping decreases from 0.22 in slow walking to 0.16 and 0.14 in the two classes with arm motion, and the error of the hand payload from 0.086 to 0.069 and 0.067. Leg motor zero offsets are identified best in slow walking (0.14 versus 0.18 and 0.15). Fitting 32 windows drawn from one clip of each class gives an error of 0.314--0.318, matching the best single clip of each triple.

\textbf{Rollout length.} From 32 to 128 windows (5 to 20\,s), the number of parameters with an error below 0.10 increases from 22--28 to 31--33. The error of joint friction, armature, and link masses decreases from 0.43--0.47 to 0.41--0.44 and remains above the midpoint error. In the tested range, these groups are therefore limited by the prediction error of the world model and not by the amount of data.

\textbf{Coupling metric.} Unlike $H$ in \eqref{eq:laplace}, the matrix $S$ in \eqref{eq:coupling} is not weighted by the residuals. For two parameters estimated alone, a coupling $\gamma$ also gives their estimation errors the correlation $-\gamma$. We evaluate $J_w$ at the ground-truth parameters by central finite differences, in the simulator (step 0.1 in $z$, replayed from the recorded simulator state with the recorded actions) and through the world model (step 0.01). The coupling is formed either within each held-out rollout, followed by the median over rollouts, or from $S$ averaged over the 512 held-out rollouts. Averaging removes the coupling that is specific to one rollout: it lowers the values of the simulator and leaves those of the world model nearly unchanged.

Table~\ref{tab:coupling-joints} lists the coupling between two parameters of the same joint as world model / simulator values, taking the median over the joints of a body region and over the nine clips. Its left half forms the coupling within one held-out rollout ($N=32$) and takes the median over the 512 rollouts; its right half uses the sensitivity matrix averaged over the 512 rollouts. Table~\ref{tab:coupling-groups} lists the coupling between parameter groups from the averaged sensitivity matrix. For each parameter of one group, we take the largest $|\gamma_{ij}|$ to any parameter of the other group, then the median over the group, the larger of the two directions, and the median over the nine clips. Within one rollout, the world model exceeds the simulator mainly for gain scale and damping on the leg joints. For Coulomb friction and damping it is moderately higher on arm and wrist joints and equal or lower on leg and trunk joints.

\textbf{Error correlation.} Over the parameter pairs with $|\gamma_{ij}|>0.3$ through the world model (267 per clip, sensitivity matrix averaged over rollouts), the error correlation predicted from this matrix and the correlation measured over the held-out rollouts agree with a correlation coefficient of 0.93 (0.68 over all pairs).

\begin{table*}[!t]
\centering
\caption{Coupling $\gamma_{ij}$ between two DR parameters of the same joint on Unitree G1.}
\label{tab:coupling-joints}
\footnotesize
\setlength{\tabcolsep}{3.5pt}
\begin{tabular}{lcccc@{\hspace{10pt}}cccc}
\toprule
 & \multicolumn{4}{c}{within one rollout} & \multicolumn{4}{c}{averaged over rollouts} \\
\cmidrule(lr){2-5}\cmidrule(lr){6-9}
Parameter pair & leg & trunk & arm & wrist & leg & trunk & arm & wrist \\
\midrule
$k_p$, damping & $-$0.55/$-$0.23 & $-$0.13/$-$0.03 & $-$0.57/$-$0.50 & $-$0.70/$-$0.70 & $-$0.54/$-$0.21 & $-$0.14/$-$0.03 & $-$0.57/$-$0.43 & $-$0.70/$-$0.54 \\
Coulomb friction, damping & 0.35/0.36 & 0.56/0.66 & 0.76/0.69 & 0.92/0.81 & 0.34/0.27 & 0.56/0.50 & 0.79/0.48 & 0.92/0.63 \\
$k_p$, Coulomb friction & $-$0.19/$-$0.10 & $-$0.08/$-$0.04 & $-$0.47/$-$0.35 & $-$0.71/$-$0.66 & $-$0.19/$-$0.05 & $-$0.09/$-$0.02 & $-$0.46/$-$0.19 & $-$0.72/$-$0.51 \\
$k_p$, motor offset & 0.19/0.16 & $-$0.13/$-$0.07 & $-$0.13/$-$0.10 & $-$0.24/$-$0.22 & 0.16/0.12 & $-$0.11/$-$0.06 & $-$0.11/$-$0.06 & $-$0.22/$-$0.20 \\
motor offset, damping & $-$0.01/0.02 & 0.03/0.00 & $-$0.01/0.00 & 0.00/0.00 & $-$0.01/0.02 & 0.02/0.00 & 0.00/$-$0.01 & 0.01/0.00 \\
\bottomrule

\end{tabular}
\end{table*}

\textbf{One-joint model of the coupling between gain and damping.} Consider one joint driven by its PD position actuator,
\begin{equation}
m\ddot q+(k_d+b)\,\dot q+\tau_c\,\mathrm{sgn}(\dot q)=\eta\,k_p\,(q^\ast-q)+\tau_e,
\label{eq:onejoint}
\end{equation}
where $m$ is the joint-space inertia plus the armature, $k_p$ and $k_d$ are the actuator gains, $q^\ast$ is the position target, and $\tau_e$ collects gravity, inter-joint coupling, and contact torques. The DR parameters are the joint damping $b$, the Coulomb friction $\tau_c$, and the gain scale $\eta$. Let $x_\vartheta=\partial q/\partial\vartheta$ denote the sensitivity of the joint position to a parameter $\vartheta$, for a fixed target and a $\tau_e$ that does not depend on the parameters of this joint. Differentiating \eqref{eq:onejoint} away from velocity reversals gives the same linear operator for every parameter, $\mathcal{A}x=m\ddot x+(k_d+b)\dot x+\eta\,k_p\,x$, with different right-hand sides:
\begin{equation}
\mathcal{A}x_b=-\dot q,\qquad
\mathcal{A}x_{\tau_c}=-\mathrm{sgn}(\dot q),\qquad
\mathcal{A}x_\eta=k_p\,(q^\ast-q).
\end{equation}
Substituting $k_p(q^\ast-q)$ from \eqref{eq:onejoint} yields
\begin{equation}
x_\eta=-\frac{k_d+b}{\eta}\,x_b-\frac{\tau_c}{\eta}\,x_{\tau_c}+\frac{1}{\eta}\,\mathcal{A}^{-1}\!\left[m\ddot q-\tau_e\right].
\label{eq:kp-damping}
\end{equation}
The sensitivity to the gain scale is thus a negative multiple of the sensitivity to the damping plus a remainder driven by the inertial and external torques: increasing the gain acts on the trajectory as decreasing the damping does. The coupling is strong when the viscous torque dominates the remainder. The same equations give the positive coupling between Coulomb friction and damping, whose right-hand sides $-\mathrm{sgn}(\dot q)$ and $-\dot q$ are proportional within a window in which the velocity keeps its sign, so that only a spread of joint speeds across windows separates them.

In normalized coordinates and at the DR midpoint ($\eta=1$, $b=0.5$\,N\,m\,s/rad), the coefficient of the damping sensitivity in \eqref{eq:kp-damping} is $-0.6\,(k_d+0.5)$. For the wrist roll joints of Unitree G1 ($k_d=0.91$\,N\,m\,s/rad) this predicts $-0.84$. The regression coefficient measured in the simulator is $-0.80$, with $\gamma=-0.88$ to $-0.90$ and 78--81\,\% of the squared gain sensitivity explained by the damping sensitivity (sensitivity matrix averaged over rollouts). On the knee joints ($k_d=6.3$\,N\,m\,s/rad) the remainder dominates: the measured coefficient is $-0.52$ against a predicted $-4.1$, and $\gamma=-0.22$. The one-joint model therefore explains the sign of the coupling on all joints and its magnitude only on lightly loaded joints.

\end{document}